# CILMP-Lite: A Clinician-Inspired Vision–Language Network for the Diagnosis of Potentially Malignant Oral Disorders and Cancer

**Nimai Chand Das Adhikari**[1*], **Arpana Alka**[2], **Aritra Roy**[3], **Dr. Jigar Prakash Chandra Thakkar**[4], **Dr. Amena Ranginwala**[4]

[1]*Azure Migrate, Microsoft, Hyderabad, India*

[2]*Department of Computer Science and Automation, Indian Institute of Science, Bengaluru, India*

[3]*AI & Analytics, Kantar, Bengaluru, India*

[4]*Department of Oral Pathology and Microbiology, Ahmedabad Dental College and Hospital (ADCH), Gujarat, India*

*Corresponding author: dasadhikari.nimaichand@gmail.com

## ABSTRACT

**Background:** An oral pathologist does not diagnose a lesion from pixels alone. The clinician locates the lesion, describes the findings *(“white lacy streaks”, “non-scrapable plaque”, “blanched mucosa”)* and correlates them with the known description of each disease before deciding. AI systems for oral-lesion photographs skip this reasoning: they are purely visual, and they cannot say which clinical finding supported a decision.

**Objective:** To propose and evaluate **CILMP-Lite** (Cross-projection Iterative Language-guided Multi-modal Prototype – Lite). This new approach mimics clinical reasoning to classify **aphthous ulcer, leukoplakia, oral lichen planus, oral submucous fibrosis (OSMF), oral squamous cell carcinoma (SCC) and normal mucosa** from intraoral photographs.

**Method:** Intraoral photographs, including clinical photographs collected at Ahmedabad Dental College and Hospital (ADCH), Gujarat, India, were pooled into a six-class dataset. The design follows the clinician's steps. (1) **Inspect:** an optional YOLO module localises the lesion. (2) **Describe:** MobileNetV2 encoder extracts the visual findings. (3) **Correlate:** the findings are compared, through cosine attention, with fixed **clinical-knowledge prototypes**. These prototypes are clinician-style descriptions of each disease, encoded once by a frozen MiniLM sentence encoder. (4) **Diagnose:** the matched clinical knowledge is fused with the visual evidence and classified. (5) **Justify:** attention weights indicate which description the image matched, and Grad-CAM shows where the evidence lies. No text is needed at inference, and the model has **2.68 M** parameters.

**Novelty:** Unlike recent large vision–language systems, CILMP-Lite uses fixed, clinician-written disease descriptions as anchors and exposes the correlation between image findings and these descriptions as an explicit, inspectable step, in a model of only **2.68 M** parameters.

**Results:** On the 272-image Phase I data, CILMP-Lite reached macro-F1 0.78. The earlier text-aligned visual models reached 0.69–0.71 on different splits; this is a development trend, not a controlled ablation. Trained on 1,295 images, CILMP-Lite reached **98.46%** test accuracy (macro-F1 0.985) and **96.60%** on a supplementary 235-image collection drawn from the same source pool. A short analysis shows that the design keeps all visual evidence, keeps the correlation soft and adds under 5% parameters. All 17 errors of the 272-image model involved leukoplakia, the class whose description overlaps most with the others.

**Conclusion:** Explicitly correlating image evidence with written clinical findings is a feasible, lightweight and interpretable approach to AI-assisted diagnosis of OPMDs and oral cancer. The accuracies are internal estimates that require patient-level, multicentre external validation.

# 1. Introduction

Lip and oral cavity cancer is the 16th most common cancer worldwide, and India reports the largest number of cases and deaths (Bray et al., 2024). Five-year survival is poor, largely because the disease is diagnosed late (Su et al., 2021). Many cases arise from clinically visible **oral potentially malignant disorders (OPMDs)**, such as leukoplakia, oral lichen planus and oral submucous fibrosis (OSMF) (Warnakulasuriya et al., 2021). Early recognition of these lesions is therefore central to prevention. Clinical diagnosis is nevertheless difficult. Benign aphthous ulcers can mimic early carcinoma, and the white lesions overlap heavily with one another (Figure 1).

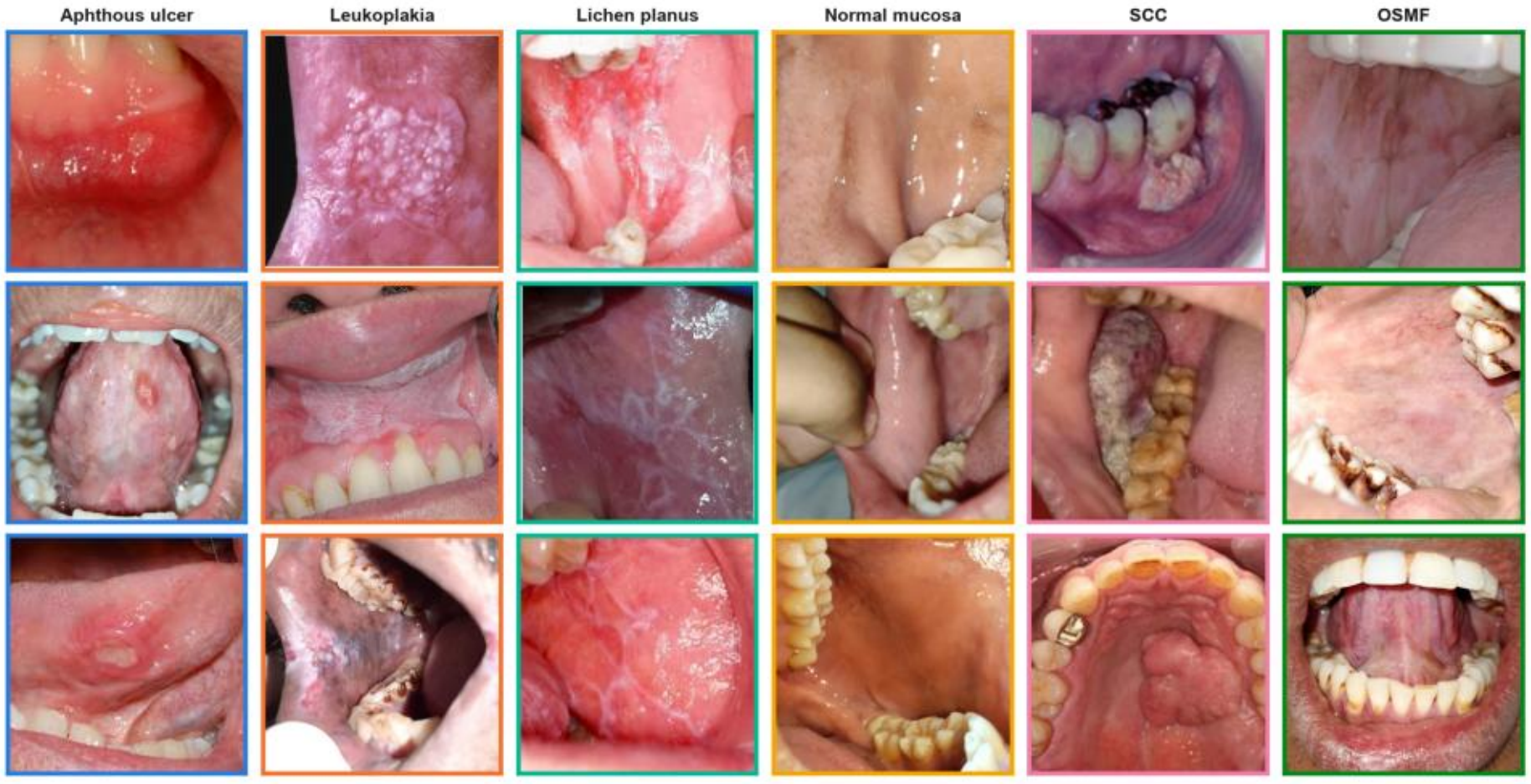

**Figure 1.** Representative intraoral photographs of the six diagnostic classes in the study dataset. Appearance varies widely within each class (site, illumination, magnification, extent), while the white lesions (leukoplakia, lichen planus, OSMF) and early SCC can look alike across classes (Source: Collected photographs).

**How a clinician reasons.** An oral pathologist works through five steps. The clinician (1) inspects the mouth and locates the lesion, and (2) describes the findings in words: colour, texture, borders and pattern. Next, the clinician (3) correlates these findings with the known description of each candidate disease to form a differential diagnosis, and (4) chooses the most consistent diagnosis. Finally, the clinician (5) justifies it by naming the decisive finding. Step 3 is the core of clinical expertise, because each disease has a compact verbal signature (Figure 2). **Leukoplakia** is *a white plaque that cannot be rubbed off*, **Lichen Planus** shows *white lacy Wickham striae*, **OSMF** presents as *blanched, leathery mucosa with restricted mouth opening*, and **SCC** as *an ulcerated mass with irregular borders*.

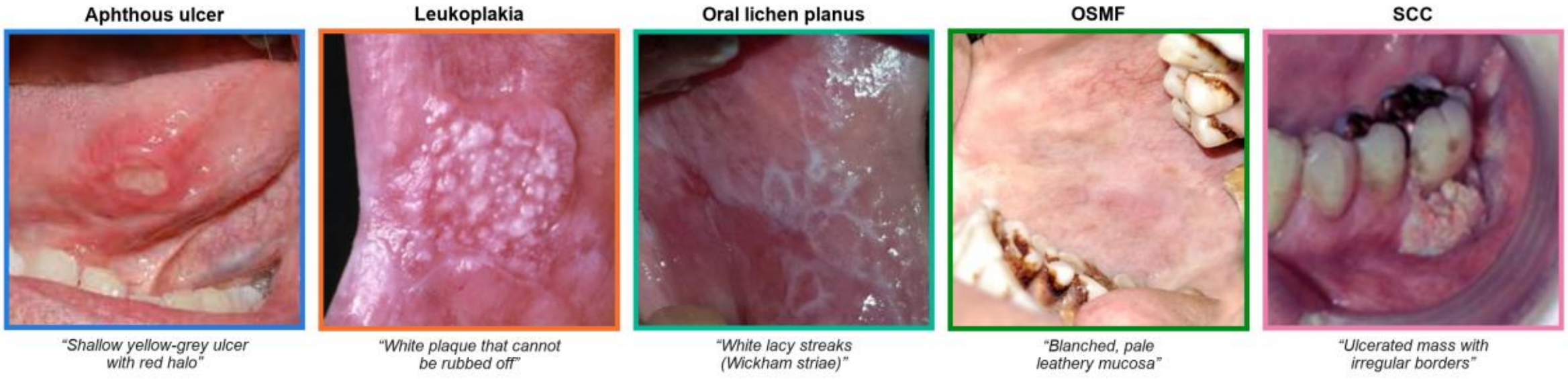

**Figure 2.** The clinical vocabulary that **CILMP-Lite** uses. Each lesion type is recognised clinically by a short verbal finding (in quotes, taken from the model's clinical-knowledge prototypes).

**What current AI misses.** Deep convolutional networks have been applied successfully to oral photographs (Warin et al., 2022; Talwar et al., 2023; Vinayahalingam et al., 2024). However, they learn every disease from pixel statistics alone. They make no use of the descriptive knowledge that defines the diseases, and they cannot say which clinical finding a decision rests on. Large vision–language models such as CLIP (Radford et al., 2021) link images and text, but they carry large text encoders and are not built around clinical findings.

**Our approach.** We propose **CILMP-Lite**, a diagnostic approach designed to **mimic the clinician's reasoning**. A YOLO module can perform the *inspection* step by localising the lesion. A compact CNN *describes* the visual findings. The visual findings are then *correlated* with fixed **clinical-knowledge prototypes**, built by encoding clinician-style descriptions of each disease. The matched knowledge is fused with the image evidence to reach a *diagnosis*. Finally, the attention weights *justify* that diagnosis by indicating which clinical description the image matched.

**Novelty of this work.** What is new in CILMP-Lite is the explicit **correlation step**. Existing oral-lesion models map an image directly to a label. CILMP-Lite instead (i) represents each disease by its **written clinical findings**, not only by image examples. It also (ii) inserts a **measurable comparison** between the image and every disease description before deciding, which yields a soft differential diagnosis. In addition, it (iii) does this with **no text encoder at inference**, because the clinical knowledge is stored inside a 2.68 M-parameter model. Finally, (iv) the **similarity of the descriptions** can be checked before training, and it indicates which diseases the model is likely to confuse. Recent oral vision–language systems share parts of this idea (Section 2.5), but, to our knowledge, none combines all four in a lightweight model.

**Contributions.** (1) A clinician-inspired diagnostic design that combines lesion localisation, visual feature extraction and explicit correlation with written clinical findings (Section 3). (2) A lightweight architecture that keeps the clinical knowledge inside the model (Section 3). (3) A short analysis of why the correlation step is safe and inexpensive, and how description similarity relates to diagnostic confusion (Section 4). (4) An evaluation across the development stages on six oral conditions (Section 5). (5) A six-class dataset of intraoral photographs that includes clinical photographs collected with written informed consent at ADCH, Ahmedabad, India (Section 5.1).

## 2. Literature Review

### 2.1 Clinical diagnosis and adjuncts

Conventional oral examination followed by biopsy remains the reference standard for OPMDs and OSCC (Su et al., 2021). Light-based and chemical adjuncts include autofluorescence, chemiluminescence, vital staining and brush cytology. A meta-analysis of 34 studies found that **none matched biopsy** in sensitivity and specificity (Mazur et al., 2021). Optical coherence tomography is promising, but it faces high equipment cost, operator-dependent interpretation and a lack of standard protocols (Esperouz et al., 2025). The earliest computational methods used handcrafted texture features on small binary tasks. Awais et al. (2020) reported 83% accuracy on autofluorescence images, and Jurczyszyn et al. (2020) reported 100% sensitivity for leukoplakia in 35 patients.

### 2.2 Deep learning on clinical photographs

Table 1 summarises the key studies. Compact networks screen well. Jubair et al. (2022) obtained an AUC of 0.928 with EfficientNet-B0, and Ramesh et al. (2025) found MobileNetV2 the better of two backbones for separating leukoplakia from other white lesions. Multi-class work has reached high internal accuracy (Warin et al., 2022; Gomes et al., 2023; Zhou et al., 2024). Detection, however, has proved harder than classification. Faster R-CNN reached AUCs of only 0.88 and 0.64 in the study by Warin et al. (2022), and an object detector trained on 300 images reached a mean average precision of just 25.4% (Y et al., 2023). Two observations recur. First, **the white lesions are harder than OSCC**: Vinayahalingam et al. (2024) report F1 of 0.825 for lichen planus and 0.796 for leukoplakia, against 0.852 for OSCC. Second, every model in Table 1 is **purely visual**.

**Table 1.** Key studies of AI on clinical photographs of oral lesions.

| Study | Data | Method | Task | Reported performance |
| --- | --- | --- | --- | --- |
| Jubair et al., 2022 | 716 photos | EfficientNet-B0 | Benign vs suspicious | Acc 85%, AUC 0.928 |
| Warin et al., 2022 | 980 photos | DenseNet / Swin; Faster R-CNN | OSCC / OPMD / normal | AUC 1.00 / 0.98 |
| Gomes et al., 2023 | 5,069 photos | InceptionV3 | 6 elementary lesions | Acc 95.09% |
| Talwar et al., 2023 | 2,178 + 440 ext. | DenseNet201, Swin-T | Suspicious vs not | F1 0.84 → 0.73 external |
| Zhou et al., 2024 | 785 photos | ResNet50; YOLOv5 | RAU / normal / other | F1 92.2%, AUC 0.99 |
| Rabinovici-Cohen et al., 2024 | 1,470 patients | Deep CNNs | OSCC + mimics | AUC 0.96, Sens 0.91, Spec 0.81 |
| Vinayahalingam et al., 2024 | 4,161 photos | Swin transformer | OSCC / OLP / leukoplakia | F1 0.852 / 0.825 / 0.796 |
| Lee et al., 2024 | 1,810 photos | EfficientNet + curriculum | Imbalanced tongue lesions | Acc 0.944 |
| Ramesh et al., 2025 | 659 photos | Xception, MobileNetV2 | Leukoplakia vs other white | Acc 89–92% |
| **This study** | **1,295 photos** | **CILMP-Lite (vision–language)** | **6 classes** | **Acc 98.46% (internal)** |

## 2.3 Evidence syntheses and generalisation

A 2024 meta-analysis pooled a sensitivity of 89.9%, a specificity of 89.2% and an AUC of 0.938 for AI-assisted clinical imaging, with clinical photography the most accurate modality but high heterogeneity (Li et al., 2024). Reviews cite sensitivities of 0.85–0.92 and AUCs of 0.93–0.97 on datasets of about 1,000–4,000 images (Mirfendereski et al., 2025; de Chauveron et al., 2024). They highlight **dataset heterogeneity, class imbalance and limited explainability**, and they call for robust datasets and standardised protocols. Performance also **falls on external data**. Talwar et al. (2023) report F1 falling from 0.84 to 0.73, and a malignant-transformation model fell from a c-index of 0.95 to 0.82 (Adeoye et al., 2021). In histopathology, a dysplasia-grading model's AUC fell from 0.793 to 0.669 (accuracy 86.5% externally) (Peng et al., 2024). General multimodal language models are not yet a substitute. ChatGPT-4 recognised leukoplakia from images but needed clinical history to diagnose SCC reliably (Schmidl et al., 2025).

## 2.4 Language, knowledge and prototypes

CLIP learned a joint image–text space from 400 million web pairs (Radford et al., 2021). It has been adapted through learned prompts (CoOp; Zhou et al., 2022) and to medicine (MedCLIP, Wang et al., 2022; BiomedCLIP, Zhang et al., 2023), Their class-text embeddings can be computed once and cached, so only the image encoder runs at inference, but those image encoders are large and the prompts are generic or learned rather than clinical. The underlying mechanism, projecting image features into a text-embedding space and scoring by similarity, goes back to DeViSE (Frome et al., 2013) and label-embedding classification (Akata et al., 2016). **Classification by description** compares images with descriptive attributes of each class and improves interpretability (Menon & Vondrick, 2023). Concept bottlenecks follow a similar idea (Koh et al., 2020; Yang et al., 2023). **Prototype networks** classify by distance to class prototypes estimated from images (Snell et al., 2017; Chen et al., 2019). **Low-rank adaptation** shows that a small rank suffices to steer large representations (Hu et al., 2022).

### 2.5 Research gap

Most oral-lesion models are purely visual and are rarely explained in clinical terms. Oral-specific vision–language work has begun to use clinical text. CSI emulates an expert clinician's diagnostic reasoning with a fine-tuned CLIP model and the ChatGLM-6B language model (Mashayekhi et al., 2025). OralGPT trains a 7-billion-parameter vision–language model with expert-written captions (Zhang et al., 2025), and DyCoP represents oral diseases through category and component prototypes learned from images (Wang et al., 2025). These systems are large, or they derive their prototypes from images. To our knowledge, no lightweight model has used fixed, clinician-written disease descriptions as anchors and exposed the image-to-description correlation as an inspectable step. CILMP-Lite is designed to fill this gap.

## 3. The CILMP-Lite Approach

### 3.1 Design principle: mimicking clinical reasoning

Each stage of CILMP-Lite corresponds to a step of the clinician's diagnostic process (Figure 3). *Inspect* and *describe* are standard in computer vision. The **new step is correlation with known disease descriptions**: instead of mapping visual features directly to a label, CILMP-Lite first compares what the image shows with how each disease is described clinically. It then decides from **both** the image evidence and the matched clinical knowledge.

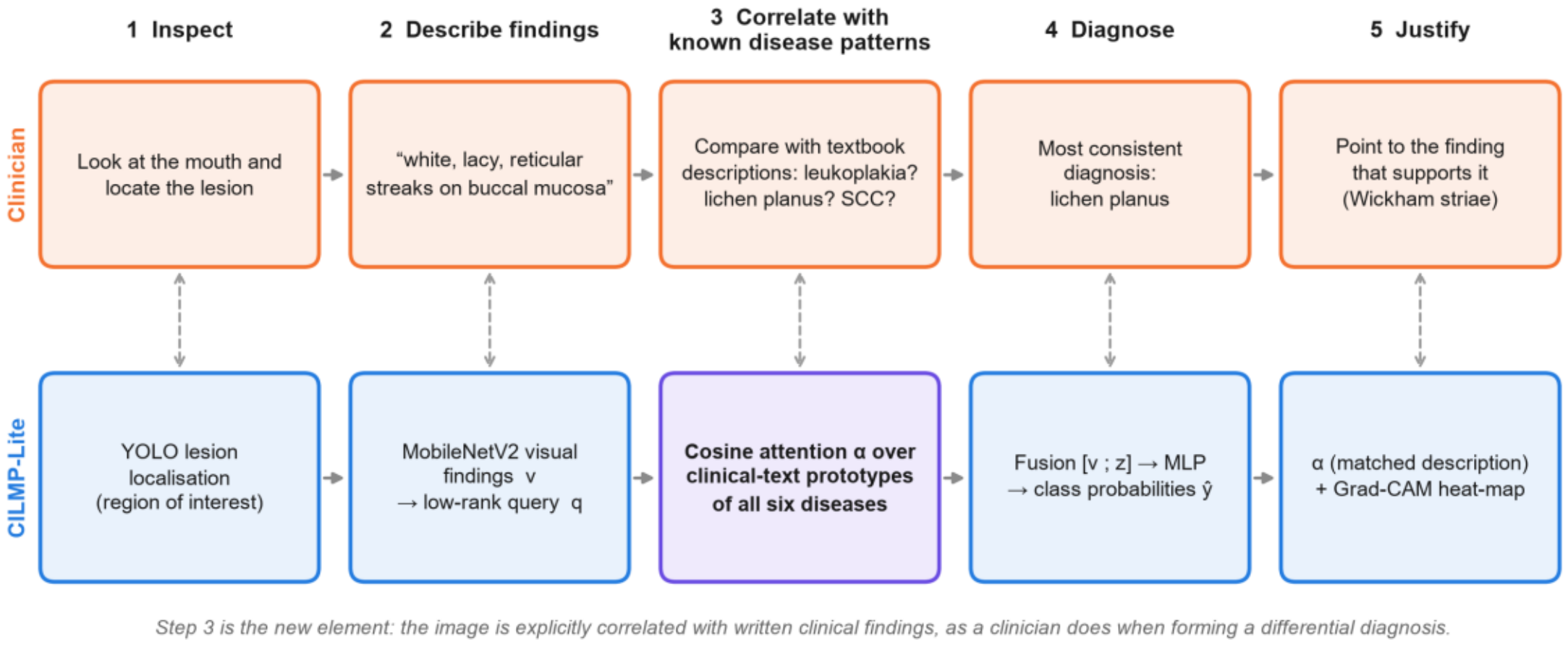

**Figure 3.** Correspondence between the clinician's diagnostic reasoning (top) and the CILMP-Lite design (bottom). YOLO lesion localisation (inspection) is an optional module in the current build. MobileNetV2 extracts the visual findings, cosine attention correlates them with the clinical-knowledge prototypes (the new element), the fused evidence gives the diagnosis, and attention weights with Grad-CAM provide the justification.

### 3.2 Original framework and implemented network

Figure 4 reproduces the framework as originally designed in the dissertation. It starts with visual feature extraction. A projection into the space of the **textual clinical prototypes** follows, and prototype attention produces the weights $\alpha_k$ and a weighted prototype $Z = \Sigma\, \alpha_k P_k$. Then come feature fusion with the skip-connected visual features, the classifier and Grad-CAM explainability. Figure 5 shows the solution as built, with all tensor dimensions, including the optional YOLO pre-step.

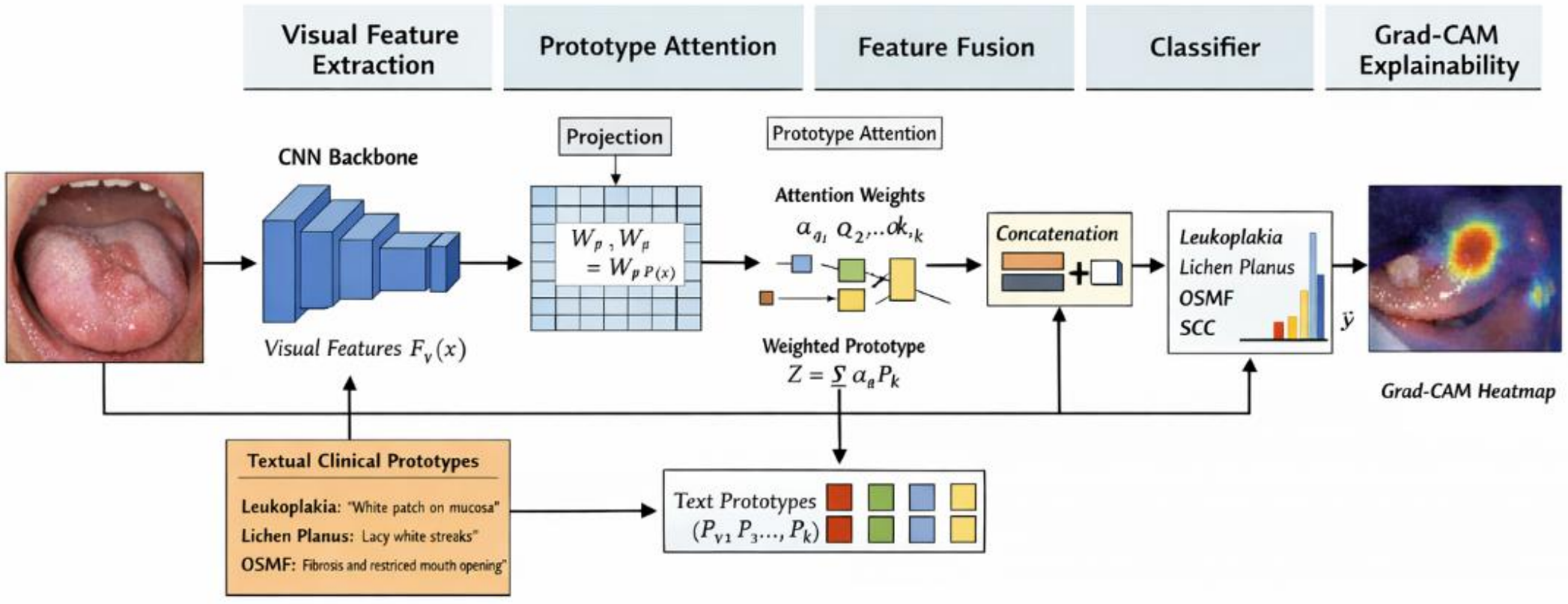

**Figure 4.** Original CILMP-Lite framework diagram

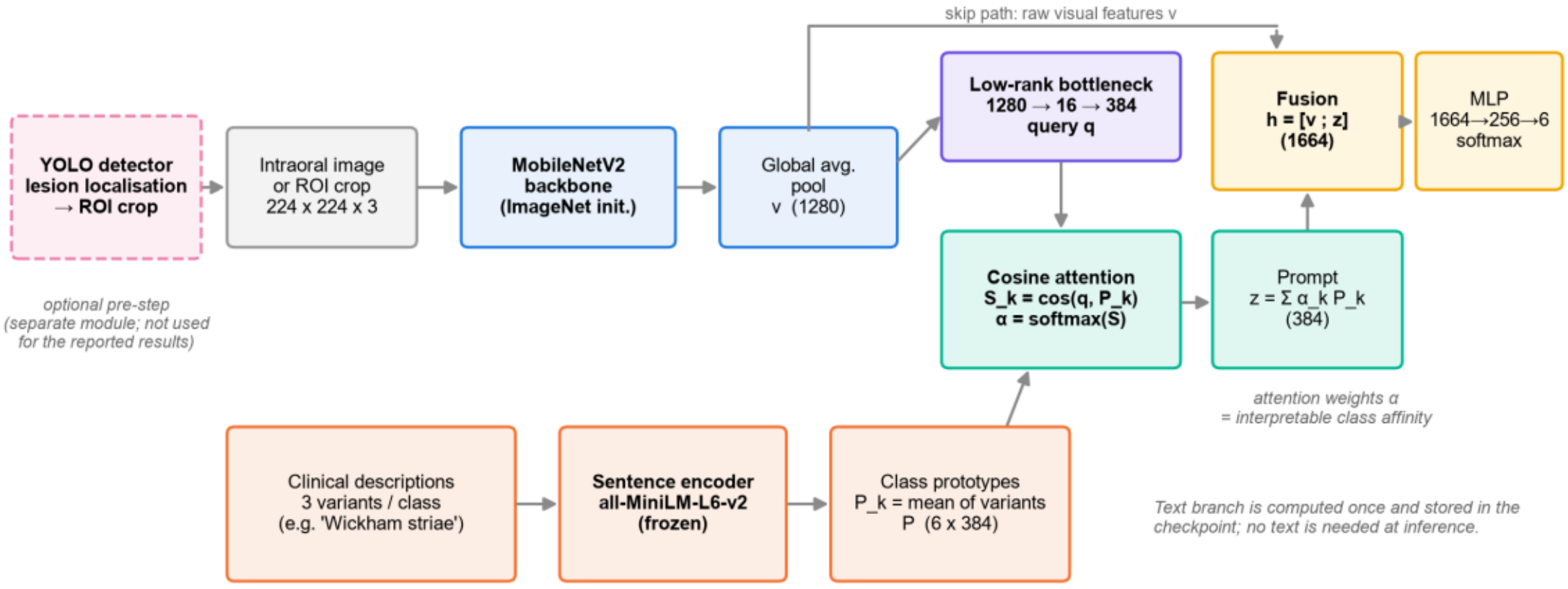

**Figure 5.** CILMP-Lite solution with tensor dimensions. The dashed YOLO stage is an optional lesion-localisation pre-step implemented as a separate module; all results reported in Section 5 were obtained on full images. The clinical-knowledge branch (bottom) is computed once and stored in the model, so at inference only the image path runs.

## 3.3 Solution build and the role of YOLO

The solution was built as separate modules:

- **Lesion localisation (YOLO).** A YOLO detector (Ultralytics; Jocher et al., 2023) is integrated as an optional cropping step. It is a sidebar option in the DenseNet121 Streamlit application and part of a YOLO + DenseNet121 notebook. It crops the highest-confidence box for display, and Grad-CAM is used if no box is found. No lesion bounding-box annotations were available, so the detector ran with generic COCO-pretrained weights (YOLOv8s, after the YOLOv12s weights failed to download). It returned non-lesion objects or no boxes. **YOLO was therefore not used for any reported CILMP-Lite result.**
- **CILMP-Lite classifier.** A separate Streamlit application loads a CILMP-Lite checkpoint and displays the prediction, top-K class probabilities and a Grad-CAM heat-map. The model also computes the attention weights $\alpha$, but the application does not yet display them. The application's checkpoint shares the architecture and clinical prototypes of the evaluated model but is a separately trained weight file. The results in Section 5 come from the evaluated checkpoint produced by the training notebook.

Training YOLO on annotated oral-lesion boxes and joining the two modules into one pipeline are the first planned extensions (Section 6).

## 3.4 Encoding clinical knowledge as prototypes

For each disease k, three short clinician-style descriptions $t_{k,1}$, $t_{k,2}$, $t_{k,3}$ state its defining findings (Table 2). Each is encoded by a frozen sentence encoder $E_T$ (all-MiniLM-L6-v2; Reimers & Gurevych, 2019; Wang et al., 2020) into a 384-dimensional vector. The **clinical-knowledge prototype** is their mean:

$$P_k = (1/3) \, \Sigma_{j=1…3} \, E_T(t_{k,j}) \in \mathbb{R}^{384}, \qquad k = 1, …, 6 \tag{1}$$

Averaging three phrasings reduces dependence on any single wording. The six prototypes are computed once, frozen and stored inside the model, like the textbook knowledge a clinician brings to every case.

**Table 2.** Clinical descriptions used to build the clinical-knowledge prototypes.

| Class | Description 1 | Description 2 | Description 3 |
| --- | --- | --- | --- |
| Aphthous ulcer | Small painful ulcer with red halo. | Shallow yellow-grey ulcer in the mouth. | Recurrent painful canker sore. |
| Leukoplakia | White plaque that cannot be rubbed off. | Thickened white patch on oral mucosa. | Non-scrappable white lesion. |
| Lichen planus | White lacy streaks known as Wickham striae. | Reticular white pattern on the cheek. | Inflammatory white lacy streaks. |
| Normal mucosa | Healthy pink oral tissue. | Normal smooth mucosa with no inflammation. | Standard healthy mouth lining. |
| OSMF | Blanched mucosa, restricted mouth opening. | Oral fibrosis with limited jaw movement. | Pale leathery mucosa and stiffness. |
| SCC | Ulcerated mass with irregular borders. | Malignant growth with tissue destruction. | Indurated ulcerated lesion. |

## 3.5 Correlating visual findings with clinical knowledge

An ImageNet-initialised MobileNetV2 (Sandler et al., 2018) gives the visual findings $v \in \mathbb{R}^{1280}$. These are translated into the language space through a rank-16 **cross-projection**, then correlated with every disease description by cosine similarity:

$$q = W_2 \, \text{ReLU}(W_1 v + b_1) + b_2, \qquad W_1 \in \mathbb{R}^{16 \times 1280}, \; W_2 \in \mathbb{R}^{384 \times 16} \tag{2}$$

$$s_k = \cos(q, P_k), \qquad \alpha_k = \exp(s_k) / \Sigma_j \exp(s_j), \qquad z = \Sigma_k \, \alpha_k P_k \tag{3}$$

The weights $\alpha_k$ form a **soft differential diagnosis**: how far the image matches each disease description. The vector $z$, clinical knowledge weighted by that match, is the **clinical-knowledge prompt** for the case.

## 3.6 Diagnosis and justification

A clinician weighs the matched description together with what is actually seen. In the same way, $z$ is concatenated with the **raw visual findings** $v$ through a skip connection, and a two-layer network makes the diagnosis:

$$h = [v ; z] \in \mathbb{R}^{1664}, \qquad \hat{y} = \text{softmax}( W_4 \, \text{Dropout}_{0.3}( \text{ReLU}(W_3 h ))) \tag{4}$$

The network is trained end-to-end with cross-entropy loss, with the prototypes frozen and the attention not directly supervised. The prediction can be justified by $\alpha$, which indicates the matched clinical description, and by a Grad-CAM map (Selvaraju et al., 2017), which shows where the evidence lies.

**Algorithm 1 — CILMP-Lite**

```
Offline:   P_k ← mean_j MiniLM(t_k,j)  for the six diseases      # clinical knowledge, frozen
Training:  Adam (lr 1e-4), batch 16, class-weighted sampling, crop/flip/colour augmentation
  for each batch (x, y):
    v ← MobileNetV2(x)                                           # describe visual findings
    q ← W2·ReLU(W1·v)                                            # translate to language space (rank 16)
    α ← softmax(cos(q, P_k));  z ← Σ α_k P_k                     # correlate with clinical knowledge
    ŷ ← MLP([v ; z]);  minimise CE(ŷ, y)                         # diagnose
```

```
  keep the epoch with the lowest validation loss
Inference: [optional YOLO crop] → x → v → α, z → ŷ;  explain with α and Grad-CAM
```

### 3.7 Novelty compared with existing approaches

Table 3 places CILMP-Lite against related paradigms. Its novelty does not lie in any single component, since MobileNetV2, sentence encoders, attention and Grad-CAM are all established. It lies in **how they are arranged to reproduce clinical correlation**. Fixed, clinician-written disease descriptions act as the reference against which every image is compared. The comparison is an explicit, inspectable intermediate step, and the whole model stays small with no text encoder at inference.

**Table 3.** CILMP-Lite compared with related AI paradigms.

| Approach | Uses clinical descriptions? | Explicit correlation step? | Text model at inference | Size |
|---|---|---|---|---|
| Standard CNN (DenseNet, EfficientNet …) | No | No | No | 4–140 M |
| Prototype networks | No (image-derived prototypes) | Partly (compares to examples) | No | Backbone |
| CLIP / BiomedCLIP zero-shot | Generic prompts | Partly | No (cached embeddings) | > 100 M |
| Prompt learning (CoOp) | Learned, not clinical | No | No (cached embeddings) | > 100 M |
| **CILMP-Lite (ours)** | **Yes, clinician-style findings** | **Yes** | **No** | **2.68 M** |

## 4. Why the Clinical-Correlation Step Helps

A new medical technique should be safe and predictable, not just accurate on one dataset. This section gives three properties of the design, each with a short proof and its clinical meaning. All numbers are computed from the trained model.

**Proposition 1 (No visual evidence is lost, at small cost).** *Because of the skip connection, CILMP-Lite can represent everything the same network without the clinical branch can, so its best achievable training fit is never worse. The branch adds 125,328 parameters (+4.9%) and about 0.04% computation. Its rank-16 projection is 18.2× smaller than a full projection (27,024 versus 491,904 parameters).*

***Proof (sketch).*** Setting the classifier weights attached to $z$ to zero recovers the visual-only network exactly, so its functions are a subset of CILMP-Lite's and the minimum training loss cannot increase. The counts follow from the layer sizes in Figure 5. Since $z = \Sigma\, \alpha_k P_k$ with fixed $P_k$, the $z$-weights act only through a $256 \times 6$ product with the prototype matrix, so there are at most 1,536 effective weights. ■

**Clinical meaning.** Adding textbook knowledge never forces the model to ignore what it sees. The knowledge enters as a compact, bounded summary of six descriptions, not as many free parameters that could memorise a small dataset.

**Proposition 2 (The correlation is soft).** *Because cosine similarities lie in $[-1, 1]$, every attention weight stays within $[0.026, 0.596]$ for any image, so the model never commits entirely to one description and gradients through the correlation step never vanish.*

***Proof (sketch).*** $\alpha_k$ is smallest when its similarity is $-1$ and all others are $+1$, giving $1/(1 + 5e^2) = 0.026$, and largest in the opposite case, giving $e^2/(e^2 + 5) = 0.596$. Within this range the softmax derivative $\alpha_k(1 - \alpha_k)$ is at least 0.025. ■

**Clinical meaning.** This mirrors a differential diagnosis: every candidate disease keeps some weight, and the decision combines the clinical match with the visual evidence.

> **Proposition 3 (Similar descriptions limit separation).** *For any image and any two diseases $k$ and $j$, the difference in their similarity scores is at most $\sqrt{2(1 - \cos(P_k, P_j))}$. The more two clinical descriptions resemble each other, the less the clinical branch alone can separate the two diseases.*

***Proof (sketch).*** $s_k - s_j = \hat{q} \cdot (\hat{P}_k - \hat{P}_j)$, which by the Cauchy–Schwarz inequality is at most $\|\hat{P}_k - \hat{P}_j\| = \sqrt{2 - 2\cos(P_k, P_j)}$. ■

**Clinical meaning.** This makes it possible to check, **before training**, which diseases the written descriptions fail to separate (Figure 6). The closest pairs were normal mucosa–OSMF (similarity 0.77) and leukoplakia paired with lichen planus, OSMF or normal mucosa (0.65). Leukoplakia has the most central description, with average similarity 0.61 to the other classes. Section 5.3 shows that leukoplakia and OSMF are also involved in most of the model's errors.

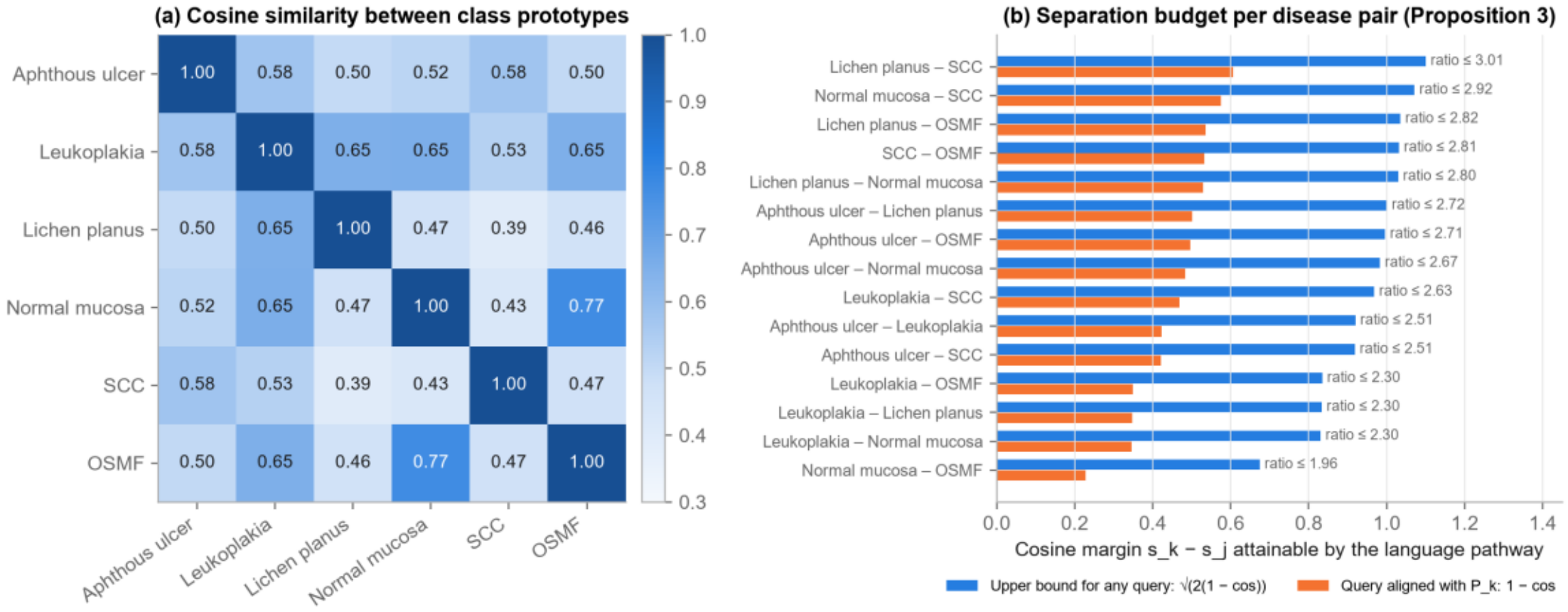

**Figure 6.** Geometry of the clinical-knowledge prototypes in the trained model. (a) Similarity between the six disease descriptions. (b) Maximum separation that the clinical branch can provide for each pair (Proposition 3).

**Table 4.** Parameter and computation budget of CILMP-Lite (from the trained model).

| Component | Parameters | Share | Computation per image |
| --- | --- | --- | --- |
| MobileNetV2 visual encoder | 2,223,872 | 83.0% | ≈ 300 M operations |
| Cross-projection (1280 → 16 → 384) | 27,024 | 1.0% | 26,624 |
| Clinical prototypes (6 × 384, frozen) | stored, not trained | — | 4,608 |
| Classifier (visual + clinical inputs) | 427,782 | 16.0% | 427,520 |
| **Total** | **2,678,678** | **100%** | **≈ 300.5 M** |
| Added by the clinical-correlation branch | 125,328 (+4.9%) | | ≈ +0.04% |

# 5. Experimental Evaluation

## 5.1 Data and training

**Data collection.** The study was conducted in the Department of Oral Pathology and Microbiology, Ahmedabad Dental College and Hospital (ADCH), Ahmedabad, Gujarat, India, during 2023–2026. Intraoral photographs were obtained from patients attending the Department of Oral Medicine and Radiology, ADCH, after written informed consent for photography of the oral cavity. The protocol covered non-dysplastic ulcerative lesions (aphthous ulcer), OPMDs (leukoplakia and OSMF), oral squamous cell carcinoma, and normal mucosa from different sites (tongue, buccal mucosa, labial mucosa, palate and floor of mouth). Oral lichen planus was added as a sixth class during the study, and other oral lesions were excluded. The 1,295 Phase II images were collected at ADCH.

Clinical photographs of the six classes were collected in two phases. Phase I had 274 images, and Phase II had 1,295 images in the final training archive. A supplementary collection of 235 images, from the same source pool, was held aside. The CNN baselines (six ImageNet models fine-tuned with timm, AdamW, 25 epochs) used a **236-image subset of Phase I**, with only 9 lichen planus and 15 OSMF images, and an 80/20 split (48 validation images). The final CILMP-Lite model was trained on Phase II with a stratified 70/15/15 split (906/194/195 images) for 50 epochs. The epoch with the lowest validation loss (epoch 11) was kept. All splits were made at image level.

## 5.2 Development of the approach

Table 5 and Figure 7 trace the development. The first vision–language models (Stage A) **aligned** image features with the text embeddings through an auxiliary loss but diagnosed from the visual features alone. They reached macro-F1 0.69–0.71. CILMP-Lite with the explicit correlation step and skip fusion (Stage B) reached **0.78** on 272 Phase I images. Between Stages A and B, the architecture, loss, dropout and random split all changed, so this is a **development trend, not a controlled ablation**. The Stage B result is comparable to the best fine-tuned CNN (DenseNet121, 0.79) with 2.6× fewer parameters, and above the similarly sized MobileNetV3-Large (0.61). The held-out sets differ, however. Per-class F1 did not improve uniformly: lichen planus fell from 0.86 (Stage A2) to 0.67 (Stage B). With the 1,295-image Phase II data and the same model (Stage C), test accuracy reached **98.46%**. OSMF F1 rose from 0.62 to 0.98 and lichen planus from 0.67 to 0.98, as their image counts grew from 22 to 324 and from 21 to 142. These gains reflect more training data rather than the correlation step.

**Table 5.** Results on the held-out split of each experiment (held-out sets differ; read as a development trend).

| Model | Data | Held-out n | Accuracy | Macro-F1 | Params (M) |
| --- | --- | --- | --- | --- | --- |
| Fine-tuned MobileNetV3-Large | 236-image Phase I subset | 48 | 0.729 | 0.606 | 4.21 |
| Fine-tuned DenseNet121 (best CNN) | 236-image Phase I subset | 48 | 0.875 | 0.793 | 6.96 |
| Stage A1 — alignment, no correlation step | Phase I, 70/30 | 83 | 0.72 | 0.69 | — |
| Stage A2 — alignment, no correlation step | Phase I, 80/20 | 55 | 0.75 | 0.71 | — |
| Stage B — CILMP-Lite | 272 images, 70/30 | 82 | 0.79 | 0.78 | 2.68 |
| **Stage C — CILMP-Lite** | **1,295 images, 70/15/15** | **195** | **0.985** | **0.985** | **2.68** |
| Stage C — supplementary collection | 235 images (same source pool) | 235 | 0.966 | 0.965 | 2.68 |

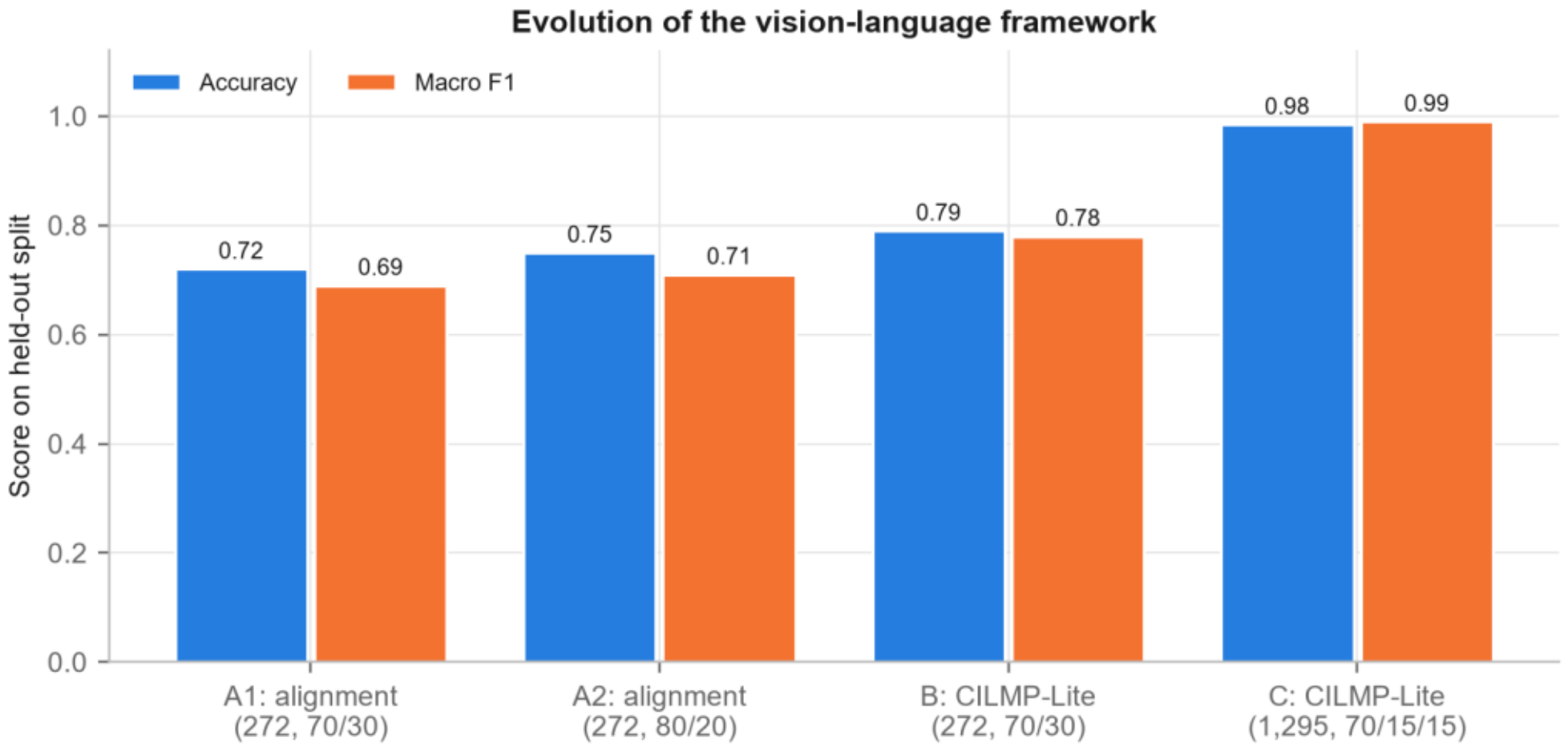

**Figure 7.** Development of the vision–language approach: alignment models without the correlation step (A1, A2) and CILMP-Lite on Phase I (B) and Phase II (C). Splits differ between stages.

### 5.3 Final model and clinically meaningful errors

The final model misclassified 3 of 195 test images (Figure 8). Recall was $\geq 0.94$ and specificity $\geq 0.98$ for every class, and both were 1.00 for SCC. On the supplementary collection (Figure 9) accuracy was 96.60%. The main error was SCC predicted as leukoplakia (3 of 38), a clinically plausible confusion for keratotic carcinomas.

**The errors concentrate on the classes with overlapping descriptions (Proposition 3).** In Stage B, **all 17 errors involved leukoplakia**. The three Stage C test errors were leukoplakia → aphthous ulcer, leukoplakia → OSMF and lichen planus → OSMF. On the supplementary collection, 7 of 8 errors were predicted as leukoplakia or OSMF. At least one of these two classes appears in each of the four most similar description pairs. Leukoplakia was also the largest Phase I class, and the white lesions are genuinely similar clinically, so description overlap is one plausible factor rather than a proven cause. Even so, the pattern suggests that **sharper written descriptions** of the white lesions are a direct way to improve the model.

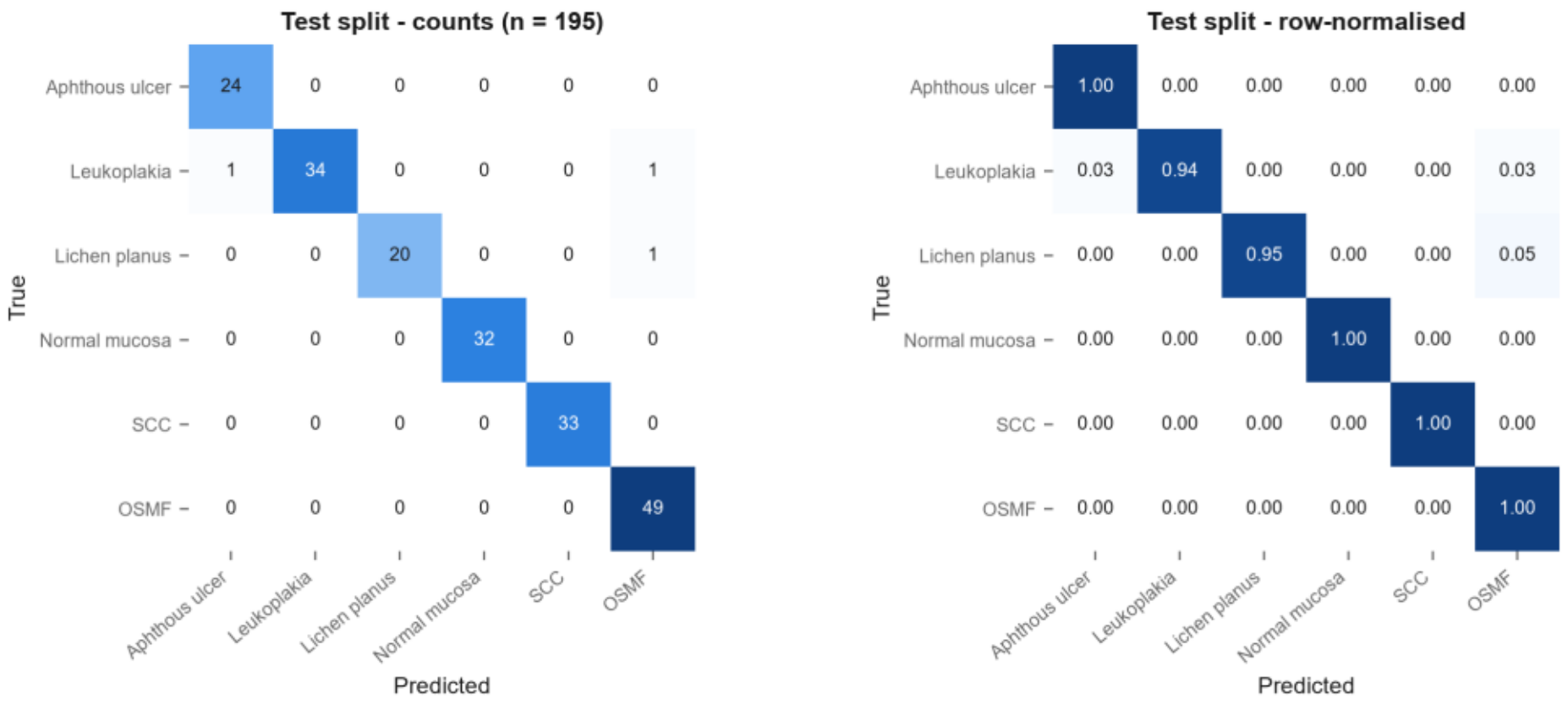

**Figure 8.** Confusion matrix of the final CILMP-Lite model on the Phase II test split (192 of 195 correct).

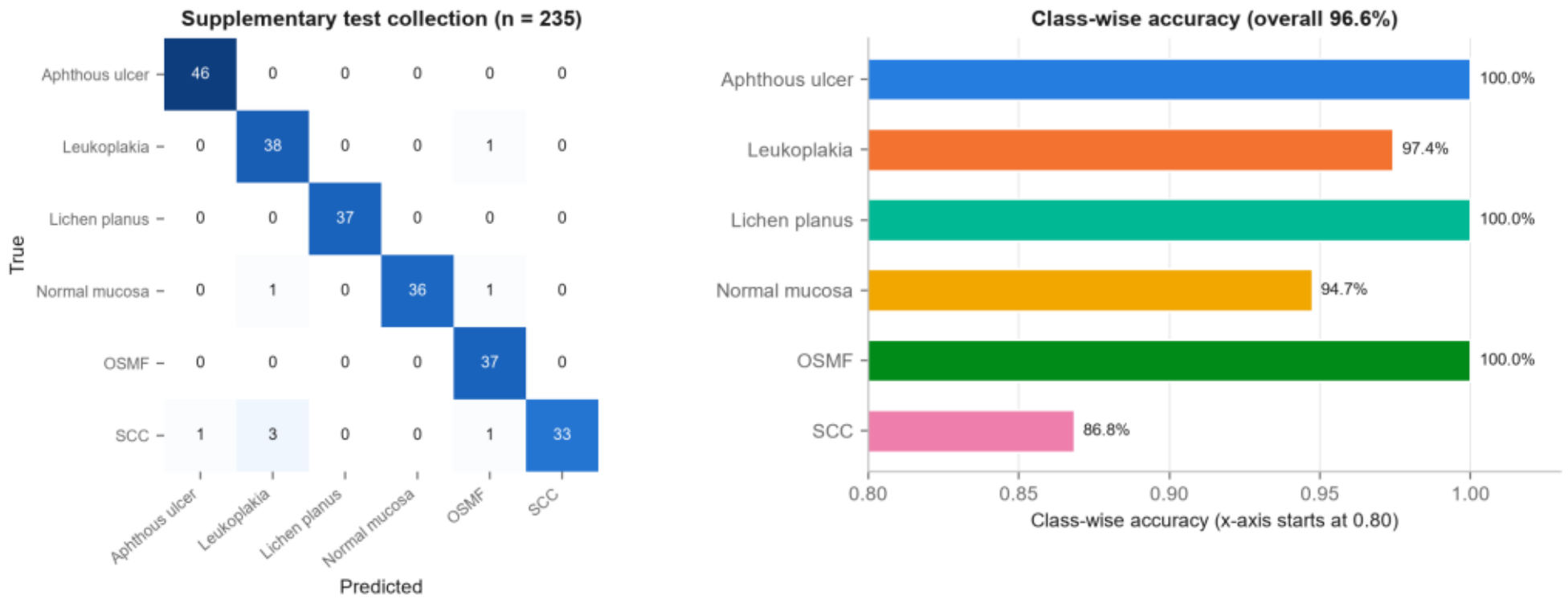

**Figure 9.** Supplementary collection (n = 235): confusion matrix and per-class recall. Most errors are SCC images predicted as leukoplakia.

## 6. Discussion

CILMP-Lite brings a familiar clinical habit into an AI model: **checking what one sees against what one knows about each disease**. Three features make it attractive for oral medicine. First, the clinical knowledge is explicit and editable. An oral pathologist can read and refine the descriptions in Table 2, and Section 4 shows which of them need sharpening. Second, the justification can be expressed in clinical terms (the matched description) as well as visually (Grad-CAM). Third, at 2.68 M parameters the model is compatible with low-resource hardware, although on-device performance has not yet been tested.

**Table 6.** Directions for strengthening the approach.

| Area | Current status | Next step |
| --- | --- | --- |
| Lesion localisation (YOLO) | Optional module with generic COCO weights; not lesion-trained | Annotate lesion boxes, train YOLO on oral lesions and classify lesion crops with CILMP-Lite |
| Explanation in the app | Prediction, top-K and Grad-CAM shown; $\alpha$ computed but not displayed | Display the matched clinical description ($\alpha$) for each case |
| Clinical descriptions | 3 short phrases per disease; white lesions overlap | Expert-written findings (homogeneity, striae pattern, induration, fibrous bands, site) |
| Text encoder | General-purpose MiniLM | Biomedical encoders such as PubMedBERT (Gu et al., 2021) |
| Correlation step | Fixed sharpness; attention not supervised | Learnable temperature; auxiliary loss so $\alpha$ points to the correct description |

## 6.1 Chairside use at ADCH: the OralSense application

**From model to clinic.** The CILMP-Lite architecture was packaged as a Streamlit web application, *OralSense*, for the Department of Oral Pathology and Microbiology, ADCH. Its purpose is to let Dr. Thakkar and the team obtain a model opinion while the patient is still in the chair. The clinician uploads an intraoral photograph taken with a smartphone or intraoral camera. The application returns the predicted lesion class with its confidence, the top-K differential with class probabilities, and a Grad-CAM heat-map of the regions that drove the prediction (Figure 10). It runs on an ordinary laptop with no GPU: on an Intel laptop processor, one prediction took about 16 ms and the Grad-CAM map about 70 ms, so the result appears effectively in real time.

**How it supports the clinical team.** (i) *Triage and referral.* The top-K list works as a ranked differential diagnosis, so a lesion whose list includes SCC or an OPMD can be prioritised for biopsy. When two classes are close, the lesion can be flagged for closer examination and biopsy rather than reassurance. (ii) *Visual check.* The Grad-CAM map shows whether the model looked at the lesion, as in both examples in Figure 10, so the clinician can discount an output that rests on the teeth or surrounding tissue. (iii) *Teaching and documentation.* Residents can compare their own differential with the model's, and cases can be saved for review. (iv) *Low cost.* The application runs on existing clinic computers and needs no special hardware.

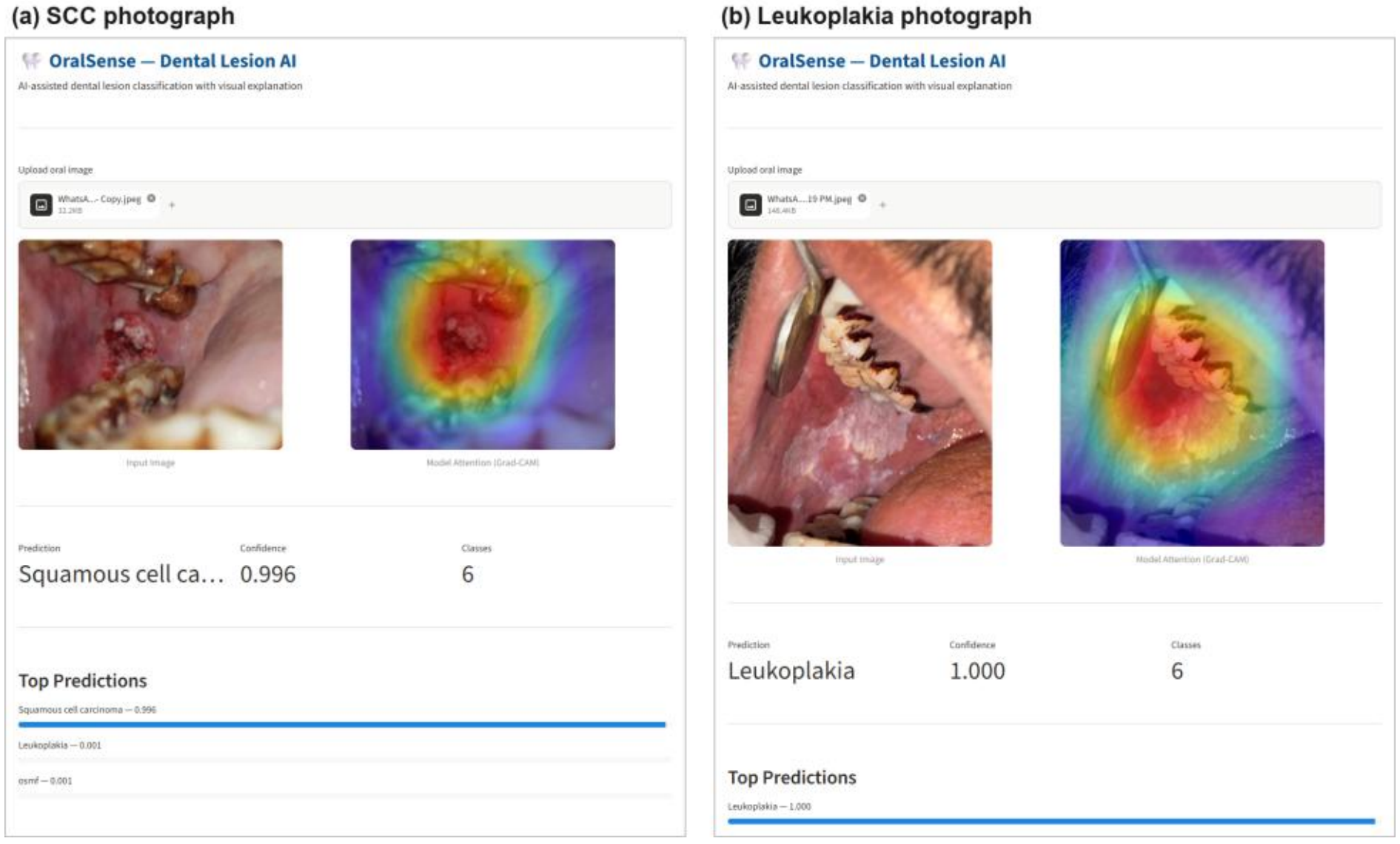

**Figure 10.** The OralSense Streamlit application running CILMP-Lite. (a) An SCC photograph predicted as SCC (confidence 0.996), with the Grad-CAM map centred on the ulcerated lesion. (b) A leukoplakia photograph of the buccal

mucosa predicted as leukoplakia (1.000), with the Grad-CAM map concentrated on the white plaque. Both photographs are from the study dataset and are illustrative examples, not a measure of the application's accuracy.

OralSense is a decision-support tool, not a diagnostic device; the final diagnosis rests with the clinician and histopathology. The current version loads an earlier CILMP-Lite checkpoint rather than the model evaluated in Section 5, does not yet display the attention weights $\alpha$, and has not been evaluated prospectively at ADCH. Planned next steps are updating the checkpoint, displaying the matched clinical description, and a prospective chairside evaluation with the ADCH team (Table 6).

**Not a replacement for the clinician, and designed to keep learning.** CILMP-Lite and OralSense are not intended to replace a dentist, oral physician or any other medical practitioner, nor to substitute for a proper diagnosis based on clinical examination and, where indicated, biopsy and histopathology. They are aids that offer a second opinion, highlight the image evidence and help prioritise referral; responsibility for every diagnosis remains with the clinician. The system is also designed to improve with use. As the ADCH team reviews cases in real time, each photograph can be stored with the clinician's confirmed diagnosis, ideally histopathologically confirmed, and the clinician's feedback on the model's output. These labelled cases can then be used to retrain the model periodically, or to update it through incremental (continual) learning, so that it adapts to the patients, cameras and lesion presentations seen at ADCH. Each updated model will need re-validation on held-out, patient-level data before use, and safeguards against forgetting earlier classes, so that learning from new cases does not reduce performance on existing ones.

# 7. Conclusion

We proposed CILMP-Lite, a clinician-inspired approach to AI diagnosis of OPMDs and oral cancer. Its novelty is an explicit step that correlates the visual findings with written clinical descriptions of each disease before diagnosis, inside a 2.68 M-parameter model that needs no text at inference. An optional YOLO module provides the inspection step. The model reached macro-F1 0.78 on 272 Phase I images and 98.46% internal test accuracy on 1,295 images. Simple analysis shows that the correlation step keeps all visual evidence, stays soft, adds under 5% parameters and reveals which diseases share overlapping descriptions. Lesion-trained localisation, expert-refined descriptions, a controlled ablation and patient-level external validation are the next steps toward an interpretable aid for early detection of oral cancer. The system is intended to support, not replace, the dentist or physician, and is expected to improve as clinician-confirmed cases and feedback are added through periodic retraining and incremental learning.